\documentclass[sigconf,nonacm]{acmart}
\usepackage{algorithm}
\usepackage{algpseudocode}

\AtBeginDocument{%
  }

\acmConference[KDD '27]
{The ACM SIGKDD Conference on Knowledge Discovery and Data Mining}
{August 1--5, 2027}
{San Jose, CA, USA}

\begin{document}

\title{UTRMAR: Bridging Continuous Guidance and Local Control for 5$'$UTR Design}

\author{Pinfeng Huang}
\authornote{These authors contributed equally to this work and share first authorship.}
\email{phuang22@ncsu.edu}
\affiliation{%
  \institution{North Carolina State University}
  \department{Department of Electrical and Computer Engineering}
  \city{Raleigh}
  \state{North Carolina}
  \country{USA}
}

\author{Xuchen Li}
\authornotemark[1]
\email{xli263@ncsu.edu}
\affiliation{%
  \institution{North Carolina State University}
  \department{Department of Electrical and Computer Engineering}
  \city{Raleigh}
  \state{North Carolina}
  \country{USA}
}

\author{Kaixiong Zhou}
\authornote{Corresponding author.}
\email{kzhou22@ncsu.edu}
\affiliation{%
  \institution{North Carolina State University}
  \department{Department of Electrical and Computer Engineering}
  \city{Raleigh}
  \state{North Carolina}
  \country{USA}
}

\renewcommand{\shortauthors}{Huang et al.}

\begin{abstract}
De novo 5$'$UTR design aims to optimize properties such as mean ribosome load (MRL) and translation efficiency (TE) while preserving the naturalness of biological sequences. Existing generative approaches, however, face limitations in controllable sequence design. Conventional autoregressive models generate in a fixed left-to-right order, limiting their ability to exploit bidirectional context or support infilling and motif-constrained generation. Discrete diffusion models enable iterative bidirectional refinement, but their categorical sampling process makes gradient-based guidance difficult, whereas continuous diffusion models are easier to guide but do not naturally produce valid discrete tokens. Here, we propose the \textbf{UTR} \textbf{M}asked
\textbf{A}uto\textbf{R}egressive model (\textbf{UTRMAR}), which combines masked autoregressive generation with local continuous denoising. UTRMAR progressively fills masked positions using bidirectional context and refines each selected nucleotide through a short continuous trajectory before mapping it back to a categorical distribution. To enable efficient training-free guidance during partial generation, UTRMAR further constructs soft estimates for unresolved positions, allowing frozen sequence-level predictors to directly guide local token selection without repeated sequence completion. Experiments on MRL and TE optimization across Human25--100 and FiveSpecies datasets show that UTRMAR consistently improves functional rewards while preserving sequence naturalness, diversity, novelty, and structural stability, and substantially mitigates the mode collapse observed in guided discrete baselines. Code and pretrained models are available at
\url{https://github.com/PinfengH/UTRMAR}.
\end{abstract}



\maketitle

\section{Introduction}

A 5$'$UTR is a short RNA sequence upstream of the coding region of an mRNA that
regulates the efficiency of protein translation~\cite{Hinnebusch2016,Leppek2018}.
Driven by the rapid development of mRNA vaccines and therapeutics, the de novo design
of 5$'$UTRs has become a central problem in RNA engineering~\cite{Pardi2018mRNAVaccines,Chaudhary2021mRNAVaccines}. Given a target
functional property such as mean ribosome load (MRL) or translation efficiency
(TE), the goal is to generate novel 5$'$UTRs that achieve high functional scores
while remaining biologically plausible. Conventional approaches rely on rational
design guided by prior biological knowledge or on wet-lab screening with massively
parallel reporter assays (MPRAs) and related high-throughput assays~\cite{Patwardhan2012MPRA,Melnikov2012MPRA}. However, these
methods are slow, expensive, and inherently limited in scale, making it impractical
to search the vast space of possible sequences for high-functioning designs.
Related molecular-learning approaches address scarce property labels through
weak supervision~\cite{Juan2024MDP} and adaptation of pretrained
representations~\cite{Diao2022MolCPT}.

Recent biological modeling includes protein interaction
prediction~\cite{Jin2024ProLLM} and alignment of protein representations
across language and geometric models~\cite{Shu2025ProteinAlignment}.
Deep generative models have emerged as an effective alternative across a wide range of discrete biological sequence generation tasks, spanning protein, DNA, and RNA design~\cite{Madani2023ProGen,Watson2023RFdiffusion,Avdeyev2023DDSM,Wang2024DRAKES,Huang2024RNADiffusion,Barazandeh2025UTRGAN}.
Recent examples include geometry-conditioned RNA inverse
folding~\cite{Wen2026GALSFold} and substrate-conditioned enzyme
generation~\cite{Du2025EnzymeGeneration}.
Two frameworks currently dominate: autoregressive models and diffusion models.
\textit{Autoregressive (AR) models} factorize a sequence into a product of
next-token conditionals and have achieved remarkable success in natural language
processing~\cite{Vaswani2017Transformer,Brown2020GPT3}. \textit{Diffusion models}
instead generate by iteratively denoising, and come in two forms. \emph{Discrete
diffusion} operates over a categorical state space and naturally captures
bidirectional context~\cite{Austin2021D3PM,Nisonoff2025DiscreteGuidance}.
In contrast, \emph{continuous diffusion} operates directly on a continuous,
differentiable latent space and is therefore well suited to gradient-guided
generation~\cite{Dhariwal2021,Chung2022DPS,Bansal2024UniversalGuidance}.

However, each framework has limitations for reward-guided 5$'$UTR design.
Standard AR models generate in a fixed left-to-right order, so each token is
conditioned only on upstream context. This is restrictive for biological
sequences, where secondary-structure base pairing and regulatory motifs may
depend on both upstream and downstream context. It also makes infilling-style
design less natural: the model must fill missing positions given surrounding
fixed sequence, or preserve user-specified motifs while optimizing the remaining
positions~\cite{Uria2014OrderlessNADE,Yang2019XLNet,Ghazvininejad2019MaskPredict,Chang2022MaskGIT}. Discrete diffusion avoids the left-to-right restriction, but property-guided generation remains difficult because reward gradients cannot be directly backpropagated through discrete
sampling states. As a result, gradient-based guidance often relies on continuous
relaxations or straight-through estimators that can introduce biased gradients
and destabilize optimization. Continuous diffusion provides a more direct
gradient-guidance interface, but applying it to discrete biological sequences is
nontrivial: the model must denoise in a continuous embedding space while still
returning valid categorical tokens.

To address these challenges, we propose \textbf{UTRMAR} (\textbf{UTR}
\textbf{M}asked \textbf{A}uto\textbf{R}egressive model), a masked autoregressive
framework for 5$'$UTR design with two coupled stages. First, an autoregressive
stage progressively fills a masked sequence by selecting unresolved positions and
conditioning on the current partial sequence. This supports bidirectional
context, infilling, and motif-constrained design because fixed tokens can appear
on either side of the position being generated. Second, a local continuous
denoising stage resolves each selected nucleotide: UTRMAR embeds the candidate
nucleotide state in a continuous space, refines it through a short denoising
trajectory, and converts it back to a categorical nucleotide distribution. This
local continuous trajectory enables gradients from a frozen sequence-level
predictor to steer the selected nucleotide directly, avoiding the biased
relaxations needed by purely discrete diffusion guidance.

To make this training-free guidance efficient under partial generation, UTRMAR
also constructs soft estimates for unresolved nucleotides. Sequence-level
predictors require a complete clean sequence, but during masked autoregressive
generation many positions remain unresolved. Instead of repeatedly completing all
unresolved positions before each reward query, UTRMAR estimates their nucleotide
distributions once and assembles a complete soft input in the predictor's
embedding space. This allows reward gradients to guide the selected nucleotide
without the prohibitive nested rollout cost of explicit completion.

Our contributions are as follows.
\begin{itemize}
    \item We introduce UTRMAR, a masked autoregressive 5$'$UTR generator that
    resolves positions through local continuous denoising, enabling gradient-based
    guidance over discrete RNA tokens.
    \item We develop an efficient training-free guidance mechanism that uses frozen
    sequence-level predictors during partial generation by constructing soft
    estimates for unresolved nucleotides.
    \item We evaluate UTRMAR on MRL and TE optimization under both Human25--100
    and FiveSpecies datasets, demonstrating consistent improvements in
    reward optimization while preserving sequence naturalness, diversity, novelty,
    and structural stability.
\end{itemize}

\section{Preliminaries and Design Objective}
\label{sec:preliminaries}

\subsection{Problem Formulation}
\label{sec:problem_formulation}

Let \(\mathcal{V}=\{\mathrm{A},\mathrm{U},\mathrm{G},\mathrm{C}\}\) denote the
RNA nucleotide alphabet, and let
\(\mathbf{x}=(x_{(1)},\ldots,x_{(L)})\in\mathcal{V}^L\) denote a 5$'$UTR
sequence of length \(L\), where \(x_{(r)}\) is the \(r\)-\(th\) nucleotide in original RNA
sequences. We are given a training dataset \(\mathcal{D}\) of 5$'$UTR sequences and first
learn an unconditional generator \(p\) that captures the natural
sequence distribution.

At design time, we are given a frozen sequence-level predictor
\(R:\mathcal{V}^L\rightarrow\mathbb{R}\), such as an MRL or TE predictor. The
goal is to sample from a reward-biased sequence distribution,
\begin{equation}
p_R(\mathbf{x})
\propto
p(\mathbf{x})
\exp\left(R(\mathbf{x})/\alpha\right),
\label{eq:reward_tilted_distribution}
\end{equation}
where \(\alpha>0\) controls how strongly the reward tilts the pretrained
distribution. This objective reweights the generator distribution toward higher-reward sequences while preserving the sequence prior learned by the pretrained model. Our goal is to approximate this target distribution through inference-time guidance, keeping the pretrained generator fixed and using the frozen predictor only during sampling.

\subsection{Autoregressive Sequence Generation}

Autoregressive models define a tractable sequence distribution by decomposing
the joint distribution into sequential conditional factors
\cite{Vaswani2017Transformer,Brown2020GPT3}. In the standard left-to-right
formulation, a sequence
\(\mathbf{x}=(x_{(1)},\ldots,x_{(L)})\in\mathcal V^L\) is factorized as
\begin{equation}
p(\mathbf{x})
=
\prod_{r=1}^{L}
p(x_{(r)}\mid x_{(<r)}),
\label{eq:ar_ltr}
\end{equation}
where \(x_{(<r)}=(x_{(1)},\ldots,x_{(r-1)})\). Each step predicts the next
token using only the prefix context.

For discrete sequences, each local conditional is commonly parameterized by a
one-step categorical prediction. Let
\(\mathbf h_r=g_\theta(x_{(<r)})\) denote the context representation computed
from the prefix, and let
\(\boldsymbol{\ell}_r=\mathbf W_\theta\mathbf h_r\in\mathbb R^{|\mathcal V|}\)
be the next-token logits. Then
\begin{equation}
p(x_{(r)}\mid x_{(<r)})
=
\mathrm{Categorical}\!\left(\mathrm{softmax}(\boldsymbol{\ell}_r)\right).
\label{eq:ar_categorical_head}
\end{equation}
This softmax head directly returns a categorical distribution over the next
nucleotide. This is the standard choice for autoregressive models, but it is not
the only way to implement a conditional next-token sampler. One can instead
first refine a continuous representation of the next token and convert it to a
discrete nucleotide only at the end. This view motivates UTRMAR: we keep the
sequential token-fixing structure of autoregression, but replace the direct
categorical prediction with a local continuous denoising process.

\subsection{Continuous Denoising and Clean Estimates}

Continuous generative models define trajectories between noise and data in a
continuous sample space~\cite{Ho2020DDPM,Song2021ScoreBased,Lipman2023FlowMatching}.
In this work, we adopt a flow-matching-style parameterization~\cite{Lipman2023FlowMatching}, where generation is represented as a reverse trajectory from Gaussian noise to a clean latent. Let \(\mathcal{Z}\subseteq\mathbb{R}^d\) be a continuous latent space, and let
\(\mathbf z_0\sim p_0\) denote a clean data latent. We consider a denoising grid
\(1=\tau_0>\tau_1>\cdots>\tau_N=0\), where \(\tau=1\) corresponds to noise and
\(\tau=0\) corresponds to clean data.

\noindent\textbf{Forward process.}
Given a clean latent \(\mathbf z_0\) and Gaussian noise
\(\boldsymbol{\epsilon}\sim\mathcal N(\mathbf 0,I_d)\), a flow-matching path can
be written as a linear interpolation between data and noise:
\begin{equation}
\mathbf z^{(j)}
=
(1-\tau_j)\mathbf z_0
+
\tau_j\boldsymbol{\epsilon},
\label{eq:continuous_forward}
\end{equation}
where \(1=\tau_0>\tau_1>\cdots>\tau_N=0\). Thus, larger \(\tau_j\) corresponds
to a noisier latent, and \(\mathbf z^{(0)}\) denotes the initial noisy state at
\(\tau_0=1\), before any denoising update.

\noindent\textbf{Reverse process.}
The reverse process starts from the initial noisy latent
\(\mathbf z^{(0)}\sim\mathcal N(\mathbf 0,I_d)\). For \(j=0,\ldots,N-1\), a
denoising model predicts a clean estimate \(\hat{\mathbf z}_0^{(j)}\) from the
current latent \(\mathbf z^{(j)}\), optional conditioning information
\(\mathbf h\), and noise level \(\tau_j\). A simple reverse Euler update moves
the latent toward the predicted clean estimate:
\begin{equation}
\mathbf z^{(j+1)}
=
\mathbf z^{(j)}
+
\eta_j
\left(
\hat{\mathbf z}_0^{(j)}-\mathbf z^{(j)}
\right),
\qquad
\eta_j=\frac{\tau_j-\tau_{j+1}}{\tau_j}.
\label{eq:reverse_euler_prelim}
\end{equation}
After \(N\) updates, the process reaches the clean end of the grid
\(\tau_N=0\). Thus, \(\mathbf z^{(0)}\) is the initialization before denoising,
whereas \(\mathbf z^{(N)}\) is the final denoised latent.

In UTRMAR, we use this reverse process as a local sampler for one selected
nucleotide. The current latent \(\mathbf z^{(j)}\) is denoised into a predicted
clean estimate \(\hat{\mathbf z}_0^{(j)}\), which induces a soft nucleotide
distribution before the token is fixed. This differentiable pre-fixing state is
the interface used for reward guidance in Section~\ref{sec:guided_inference}.

\section{UTRMAR: Guided Local Denoising for 5$'$UTR Design}
\label{sec:utrmar}

\subsection{UTRMAR Pretraining}
\label{sec:utrmar_pretraining}

\begin{figure}
    \centering
    \includegraphics[width=\linewidth]{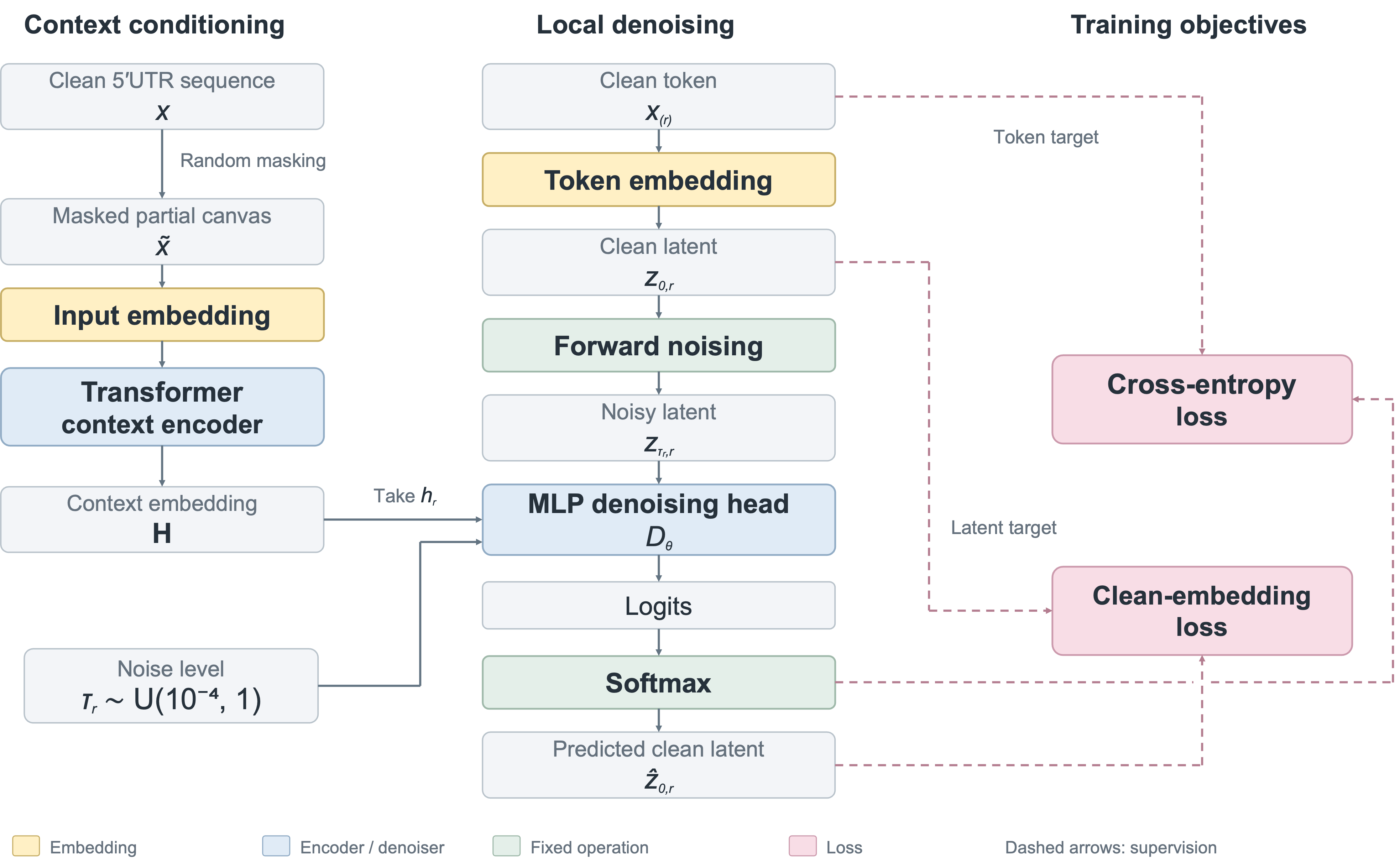}
    \caption{Training objective of UTRMAR. A clean 5$'$UTR sequence is
    randomly masked to form a partial sequence \(\tilde{\mathbf{x}}\). For each
    masked target position \(r\), the model combines the context vector
    \(\mathbf{h}_r\), the noisy latent \(\mathbf{z}_{r,\tau_r}\), and the noising
    level \(\tau_r\) to predict nucleotide logits and a clean latent estimate.}
    \Description{Flow diagram of context conditioning, local denoising,
    and training objectives. The masked sequence passes through an input
    embedding layer and a Transformer encoder. A target nucleotide is
    embedded and corrupted with noise. The denoising head combines this
    noisy latent with the target-position context and noise level to
    produce nucleotide probabilities and a clean latent estimate.
    Cross-entropy and clean-embedding losses provide supervision from
    the original nucleotide and its embedding.}
    \label{fig:utrmar_training_objective}
\end{figure}

UTRMAR is pretrained as an unconditional generator; MRL and TE labels are not
used at this stage. The goal is to learn a local denoising conditional for predicting masked
nucleotides from partial sequence context. Figure~\ref{fig:utrmar_training_objective}
illustrates the training data flow for one masked target nucleotide.

\noindent\textbf{Autoregressive context encoder.}
Given a clean 5$'$UTR sequence
\(\mathbf{x}=(x_{(1)},\ldots,x_{(L)})\in\mathcal{V}^L\), UTRMAR first
constructs a masked partial sequence \(\tilde{\mathbf{x}}\in(\mathcal V')^L\),
where \(\mathcal V'=\mathcal V\cup\{[\mathrm{MASK}]\}\). Each token is mapped to a
learnable embedding \(\mathbf e(\cdot)\in\mathbb R^d\) by multiplying its one-hot
vector with a learnable embedding matrix, and a learnable position embedding is
added before the Transformer encoder. We use \(\mathbf e(\cdot)\) to denote
UTRMAR's learned generator embedding, and later use \(\mathbf E(\cdot)\) for the
frozen predictor embedding used in reward guidance.

The embedded partial sequence is processed by a Transformer context encoder,
producing contextual embeddings
\(\mathbf H=\mathrm{Encoder}(\tilde{\mathbf{x}})\in\mathbb R^{L\times d}\).
For a masked target position \(r\), the row \(\mathbf h_r=\mathbf H[r]\) is used
as its autoregressive context vector. It summarizes the visible nucleotides and
mask pattern available for predicting the original token \(x_{(r)}\).

\noindent\textbf{Continuous denoising head.}
For each masked target position \(r\in M\), UTRMAR treats the original nucleotide
\(x_{(r)}\) as the clean target and maps it to a clean latent
\(\mathbf z_{0,r}=\mathbf e(x_{(r)})\). We sample a noising level
\(\tau_r\sim\mathcal U(10^{-4},1)\) and Gaussian noise
\(\boldsymbol{\epsilon}_r\sim\mathcal N(\mathbf{0},I_d)\), and construct the noisy
latent using the interpolation in Eq.~\eqref{eq:continuous_forward}:
\(
\mathbf z_{r,\tau_r}
=
(1-\tau_r)\mathbf z_{0,r}
+
\tau_r\boldsymbol\epsilon_r
\)
. The MLP denoising head \(D_\theta\) then predicts the masked nucleotide from
the noisy latent, the autoregressive context vector, and the noising level:
\begin{equation}
\boldsymbol{\ell}_r
=
D_\theta(\mathbf z_{r,\tau_r},\mathbf h_r,\tau_r),
\qquad
p(\cdot\mid \mathbf z_{r,\tau_r},\mathbf h_r,\tau_r)
=
\mathrm{softmax}(\boldsymbol{\ell}_r).
\label{eq:training_local_denoising}
\end{equation}

The corresponding predicted clean latent is computed as the expected nucleotide
embedding:
\(
\hat{\mathbf z}_{0,r}
=
\sum_{c\in\mathcal V}
p\!\left(
c\mid \mathbf z_{r,\tau_r},\mathbf h_r,\tau_r
\right)
\mathbf e(c).
\)

\noindent\textbf{Training objective.}
The model is trained with a cross-entropy loss on the masked nucleotide and an
auxiliary clean-embedding reconstruction loss:
\begin{equation}
\begin{aligned}
\mathcal{L}_{\mathrm{CE}}
&=
\mathbb{E}_{\mathbf{x},M,\{\tau_r,\boldsymbol{\epsilon}_r\}_{r\in M}}
\left[
\frac{1}{|M|}
\sum_{r\in M}
-\log p
\left(
x_{(r)} \mid \mathbf{z}_{r,\tau_r},\mathbf{h}_r,\tau_r
\right)
\right],\\
\mathcal{L}_{x_0}
&=
\mathbb{E}_{\mathbf{x},M,\{\tau_r,\boldsymbol{\epsilon}_r\}_{r\in M}}
\left[
\frac{1}{|M|}
\sum_{r\in M}
\|\hat{\mathbf{z}}_{0,r}-\mathbf{z}_{0,r}\|_2^2
\right],\\
\mathcal{L}
&=
\mathcal{L}_{\mathrm{CE}}+\lambda_{x_0}\mathcal{L}_{x_0}.
\end{aligned}
\label{eq:training_objective}
\end{equation}
The cross-entropy term trains the model to recover the masked nucleotide, while
the clean-embedding term stabilizes the continuous denoising trajectory used
during inference.

This design is more expressive than a one-step categorical prediction because
each masked nucleotide is resolved through a short continuous denoising
trajectory rather than a single softmax output. The intermediate continuous
states provide a differentiable pre-fixation path, which is precisely the
interface needed for gradient-based sequence-level guidance during inference.
Thus, the flow-matching-style denoising head preserves discrete nucleotide
outputs while exposing a continuous local optimization process before each token
is fixed.

\subsection{Reward-Guided Inference}
\label{sec:guided_inference}

\begin{figure*}[t]
    \centering
    \includegraphics[width=0.98\textwidth]{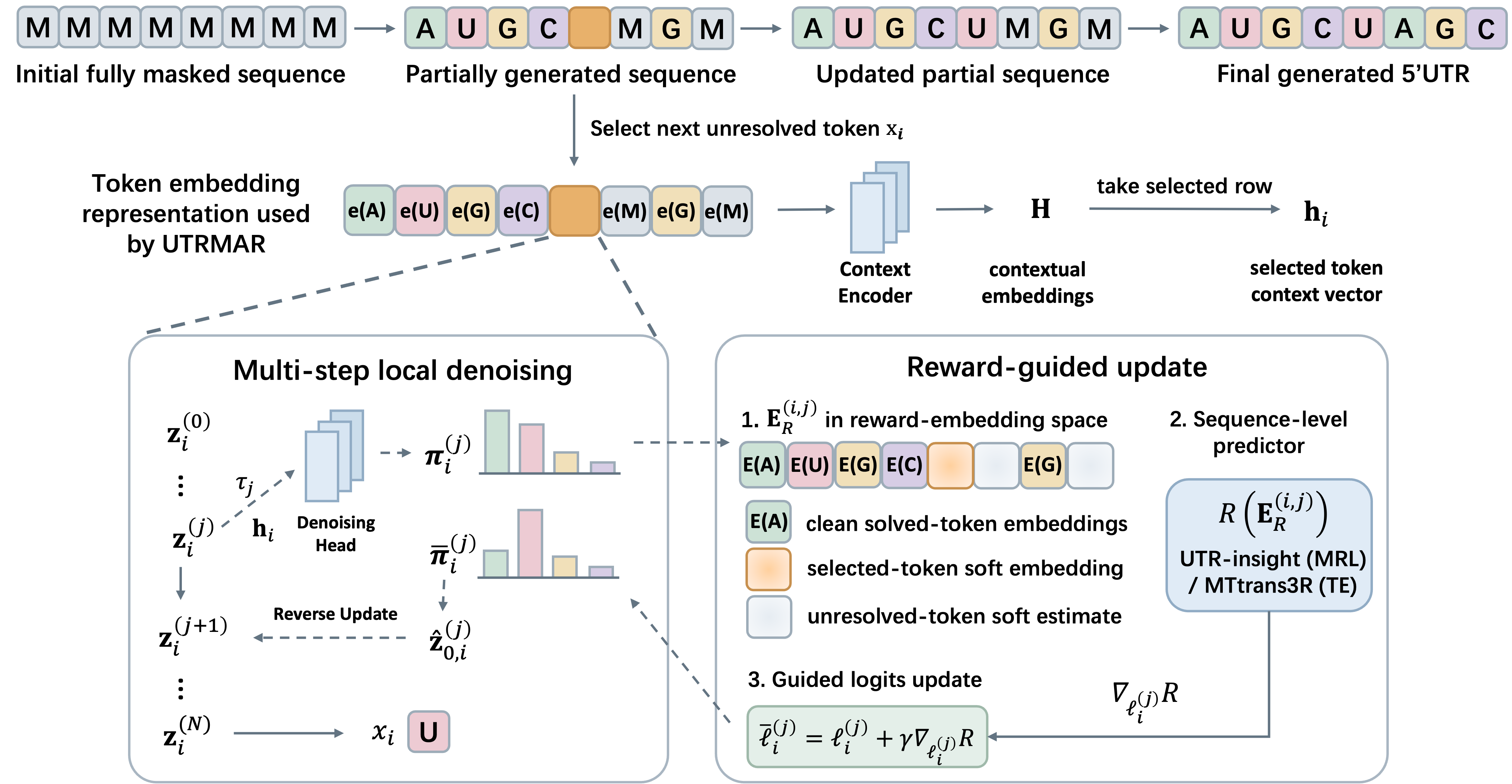}
    \caption{Overview of UTRMAR guided inference. UTRMAR follows a sequential
    decoding process over a chosen reveal order. At each generation step, the
    partial sequence is embedded and encoded into contextual representations;
    the active token is then resolved by multi-step local denoising. For guided
    inference, UTRMAR constructs a complete soft reward-model input using hard
    embeddings for committed tokens, a soft embedding for the active token, and
    one-step soft future surrogates for unresolved tokens. The resulting reward
    gradient updates only the active-token logits before the nucleotide is
    committed.}
    \Description{Workflow showing progressive completion of a masked RNA
    sequence and the local update for one selected position. A context
    encoder conditions an iterative denoising head. The reward branch
    assembles committed-token embeddings, the active token's
    probability-weighted embedding, and cached soft estimates for other
    unresolved positions. A frozen sequence-level predictor returns a
    reward gradient to the active-token logits. The updated probabilities
    determine the clean latent estimate used in the next denoising step.
    After local denoising, a nucleotide is committed and generation
    proceeds to another unresolved position.}
    \label{fig:utrmar_guided_inference}
\end{figure*}

After pretraining, UTRMAR generates a sequence by repeatedly resolving one
masked position at a time. Figure~\ref{fig:utrmar_guided_inference} illustrates
the guided inference procedure.

\noindent\textbf{Iterative denoising without guidance.}
Starting from an all-mask sequence, UTRMAR resolves one unresolved token at each
generation step. The selected position is determined by a decoding policy: it
can be left-to-right or random, while our default sampler uses a confidence-based
policy that probes unresolved positions, ranks them by predicted token
confidence, and samples the next position from a high-confidence subset. For
notation, we write the selected tokens in the reveal order: \(x_{<i}\) denotes
the tokens that have already been fixed, and \(x_i\) denotes the token currently
being generated. The partially generated sequence is encoded by the Transformer
context encoder, producing a context vector \(\mathbf h_i\) for the selected
token.

UTRMAR initializes a local latent noise
\(\mathbf z_i^{(0)}\sim\mathcal N(0,I_d)\) and refines it over a denoising grid
\(1=\tau_0>\tau_1>\cdots>\tau_N=0\), where \(N\) is the total number of denoising step. At denoising step \(j\), the denoising head predicts nucleotide logits and a soft nucleotide distribution:
\begin{equation}
\boldsymbol{\ell}_i^{(j)}
=
D_\theta(\mathbf z_i^{(j)},\mathbf h_i,\tau_j),
\qquad
\boldsymbol{\pi}_i^{(j)}
=
\mathrm{softmax}\!\left(
\boldsymbol{\ell}_i^{(j)}/T_{\mathrm{soft}}
\right),
\label{eq:inference_logits}
\end{equation}
where \(T_{\mathrm{soft}}\) is the softmax temperature. The corresponding clean
latent estimate is the expected token embedding
\begin{equation}
\hat{\mathbf z}_{0,i}^{(j)}
=
\sum_{c\in\mathcal V}
[\boldsymbol{\pi}_i^{(j)}]_c\,\mathbf e(c),
\label{eq:local_clean_estimate}
\end{equation}
where \(\mathbf e(c)\) is the pretrained generator embedding of nucleotide
\(c\), and \([\boldsymbol{\pi}_i^{(j)}]_c\) is the probability assigned to \(c\).
UTRMAR then applies the reverse update in Eq.~\eqref{eq:reverse_euler_prelim}
locally to the selected token:
\begin{equation}
\mathbf z_i^{(j+1)}
=
\mathbf z_i^{(j)}
+
\eta_j
\left(
\hat{\mathbf z}_{0,i}^{(j)}-\mathbf z_i^{(j)}
\right),
\qquad
\eta_j=\frac{\tau_j-\tau_{j+1}}{\tau_j}.
\label{eq:local_reverse_update}
\end{equation}
After \(N\) denoising steps, the final nucleotide distribution is used to fix
\(x_i\), and generation proceeds to the next unresolved token.

\noindent\textbf{Soft estimates for unresolved positions.}
The local denoising process above exposes a differentiable distribution
\(\boldsymbol{\pi}_i^{(j)}\) before the selected token is fixed, which makes it
possible to apply reward guidance during denoising. The difficulty is that
sequence-level predictors such as MRL or TE predictors expect a complete clean
sequence, whereas during partial generation only \(x_{<i}\) has been fixed and
the unresolved tokens \(x_{>i}\) are still unknown.

A direct training-free guidance strategy would explicitly complete \(x_{>i}\)
with the unguided generator before every reward query, evaluate the predictor
on the completed sequence, and backpropagate the reward to the current logits.
This follows the usual clean-sample view of diffusion guidance, but it creates
a nested rollout inside every local denoising trajectory.

UTRMAR avoids this nested rollout by constructing soft estimates for unresolved
tokens. Before guiding \(x_i\), each unresolved token \(x_k\) with \(k>i\) is
probed once using the unguided denoising head, following
Eq.~\eqref{eq:inference_logits}, to produce a soft nucleotide distribution
\(q_k\in\Delta(\mathcal V)\). These distributions are kept fixed while denoising
\(x_i\).

Let \(\mathbf E(c)\) denote the embedding of nucleotide \(c\) used by the frozen
predictor \(R\). At denoising step \(j\), UTRMAR constructs a complete soft
input \(\mathbf E_R^{(i,j)}\) in the predictor embedding space:
\begin{equation}
\mathbf E_R^{(i,j)}[k]
=
\begin{cases}
\mathbf E(x_k), & k<i,\\
\sum_{c\in\mathcal V}[\boldsymbol{\pi}_i^{(j)}]_c\,\mathbf E(c), & k=i,\\
\sum_{c\in\mathcal V}[q_k]_c\,\mathbf E(c), & k>i.
\end{cases}
\label{eq:soft_complete_input}
\end{equation}
Thus, fixed tokens use clean token embeddings, the selected token uses its
current soft embedding, and unresolved tokens use one-step soft estimates.

\noindent\textbf{Guided local update.}
The reward gradient is applied only to the current token logits:
\begin{equation}
\bar{\boldsymbol{\ell}}_i^{(j)}
=
\boldsymbol{\ell}_i^{(j)}
+
\gamma
\nabla_{\boldsymbol{\ell}_i^{(j)}}
R\!\left(\mathbf E_R^{(i,j)}\right),
\qquad
\bar{\boldsymbol{\pi}}_i^{(j)}
=
\mathrm{softmax}\!\left(
\bar{\boldsymbol{\ell}}_i^{(j)}/T_{\mathrm{soft}}
\right),
\label{eq:guided_logits}
\end{equation}
where \(\gamma\) is the guidance scale. The guided distribution
\(\bar{\boldsymbol{\pi}}_i^{(j)}\) replaces
\(\boldsymbol{\pi}_i^{(j)}\) in Eq.~\eqref{eq:local_clean_estimate}, so the
reward changes the clean estimate used by the reverse Euler update before the
nucleotide is fixed. After \(N\) guided denoising steps, the final guided distribution is used to fix \(x_i\), and generation proceeds to the next unresolved token.

\noindent\textbf{Cost reduction.}
Let \(L\) be the sequence length, \(N\) the number of local denoising steps, and
\(N_{\mathrm{roll}}\) the number of denoising steps used to explicitly complete
each unresolved future token. Explicit-completion guidance requires
\(O(LN+L^2NN_{\mathrm{roll}})\) denoising work, because future completion is
repeated inside every local denoising step. UTRMAR constructs the unresolved
soft estimates once per generation step, reducing the cost to \(O(LN+L^2)\).
We provide the derivation in Appendix~\ref{app:guidance_cost}.

\section{Results}

\subsection{Experimental Setup}
\textbf{Datasets.} We evaluate UTRMAR on two 5$'$UTR datasets. The first
(\textbf{Human25--100}) contains 16{,}739 human 5$'$UTR sequences 25--100\,nt
in length~\cite{Sample2019}; the second (\textbf{FiveSpecies}) contains 54{,}629
sequences from human, mouse, rat, chicken, and zebrafish~\cite{Chu2024UTRLM},
filtered to the same 25--100\,nt range. For UTRMAR pretraining, each dataset is randomly split into 90\% training data and 10\% validation data. For the optimization tasks, we use MRL and TE as proxies for the translational capacity of a sequence.

\noindent\textbf{Comparison with baselines.} We compare UTRMAR against representative methods for guided generative modeling and direct sequence optimization. For continuous global-latent generation, we
include \textbf{UTRGAN}~\cite{Barazandeh2025UTRGAN}, which optimizes a single
latent that encodes the entire sequence. For discrete-diffusion sampling, we
include classifier guidance (\textbf{CG})~\cite{Nisonoff2025DiscreteGuidance},
sequential Monte Carlo guidance (\textbf{SMC}), and the twisted diffusion sampler
(\textbf{TDS})~\cite{Wu2023TDS}, which steer a shared unconditional
discrete-diffusion generator directly in nucleotide space. CG, SMC, and TDS use
the same discrete-diffusion checkpoint within each pretraining setting. We additionally include Fast SeqProp~\cite{linder2021fast}
for gradient-based sequence optimization and
MOBO-5UTR~\cite{yamada2025multiobjective}
for Bayesian optimization. Unless
otherwise stated, each method generates 1{,}000 sequences per objective, and all
outputs are processed by the same evaluation pipeline.

\noindent\textbf{Reward models.}
For MRL optimization, UTRMAR and the discrete-diffusion baselines
(CG, SMC, and TDS) use the pretrained UTR-Insight
predictor~\cite{Pan2025UTRInsight} as the guidance model, whereas
UTRGAN retains its original FramePool
objective~\cite{Karollus2021MRL}.
Because these methods are guided by different models, we score
all of them with a separate MRL evaluator.
For evaluator training and assessment, the labeled
\textbf{Human25--100} data are separately partitioned into
90\% training, 5\% validation, and 5\% test sets.
This evaluator shares the pretrained UTRMAR sequence encoder
architecture but is trained separately as an MRL regressor,
using attention pooling and a two-layer MLP head with Huber
loss on normalized MRL labels.
This evaluator is never used during generation, providing
a common, optimization-independent basis for comparison.
For TE optimization, UTRMAR and the discrete-diffusion baselines
use the PC3 output of the pretrained MTtrans3R
predictor~\cite{Zheng2023Motif} for guidance, and all methods
are scored using this output in the main benchmark.
These scores quantify performance on the specified
cell-context-specific prediction objective.
To assess sensitivity to evaluator choice, we additionally
evaluate UTRMAR, CG, SMC, TDS, and UTRGAN using
UTR-LM~\cite{Chu2024UTRLM}, which is not used for guidance.
Its MRL predictor provides an alternative scoring model,
while its HEK293T TE head allows us to examine transfer
across both predictors and cellular contexts.
Appendix~\ref{app:utrlm_cross_evaluation} reports results
across three independent generation seeds.

\noindent\textbf{Evaluation metrics.} To comprehensively assess both the functional
quality and the naturalness of the optimized sequences, we report five metrics.
\textit{Mean predicted score (Mean)} is the average target score assigned by the
evaluation model---the independent MRL evaluator for MRL optimization and
MTtrans3R for TE optimization.
\textit{4-mer Pearson correlation (4-mer Corr)} is the Pearson correlation
between the 4-mer frequency profiles of the generated sequences and the natural
reference sequences, quantifying how closely the generated sequences reproduce
natural nucleotide composition.
\textit{Diversity} is the mean distance from each generated sequence to its nearest other generated sequence of the same length, measured by normalized Hamming distance, higher diversity indicates less repetitive samples. 
\textit{Novelty} is the mean normalized Hamming distance from each generated sequence to its nearest same-length sequence in the training set; higher values indicate greater departure from the training data.
\textit{Minimum free energy (MFE)} is the average minimum free energy predicted
by ViennaRNA~\cite{Lorenz2011ViennaRNA}, where lower values indicate more stable
secondary structures.

\subsection{Main Optimization Results}

Table~\ref{tab:optimization_benchmark} compares all methods on MRL and TE optimization across the \textbf{Human25--100} and \textbf{FiveSpecies} datasets. UTRMAR achieves competitive predicted rewards while maintaining high diversity and 4-mer fidelity. On Human25--100 MRL optimization, for example, it achieves a mean predicted MRL of 5.959, a 4-mer correlation of 0.734, and a diversity of 0.637.

The baselines exhibit different trade-offs. SMC and TDS achieve competitive rewards in some settings but exhibit very low diversity (0.006 and 0.004 on Human25--100 MRL), producing many duplicate sequences. UTRGAN preserves diversity but has lower 4-mer correlation than UTRMAR (0.558 vs.\ 0.734 on Human25--100 MRL). CG maintains diversity but achieves lower rewards and 4-mer fidelity. Fast SeqProp produces diverse and novel sequences, but its 4-mer correlations are negative in all four settings. MOBO-5UTR achieves competitive rewards, 4-mer fidelity, and diversity, but substantially lower novelty (0.176--0.219, compared with 0.538--0.567 for UTRMAR), indicating closer proximity to training sequences.

Under the reported configurations, UTRMAR achieves the highest mean MTtrans3R-predicted log-TE (1.120 on Human25--100 and 1.117 on FiveSpecies). UTRGAN achieves comparable predicted scores, but lower 4-mer correlation (0.549 vs.\ 0.850 on Human25--100). Because MTtrans3R predicts log-TE, negative absolute scores do not by themselves indicate unsuccessful optimization; guidance gains must be assessed relative to the corresponding unguided generator.

\noindent\textbf{Observation 1. UTRMAR is the only method that simultaneously achieves high
reward, high diversity, high novelty, and well-preserved naturalness.}

\subsection{Biological Plausibility of Generated Sequences}

\subsubsection{Guidance aligns with natural high-MRL sequence shifts.}
\begin{figure}[t]
    \centering
    \includegraphics[width=\columnwidth]
    {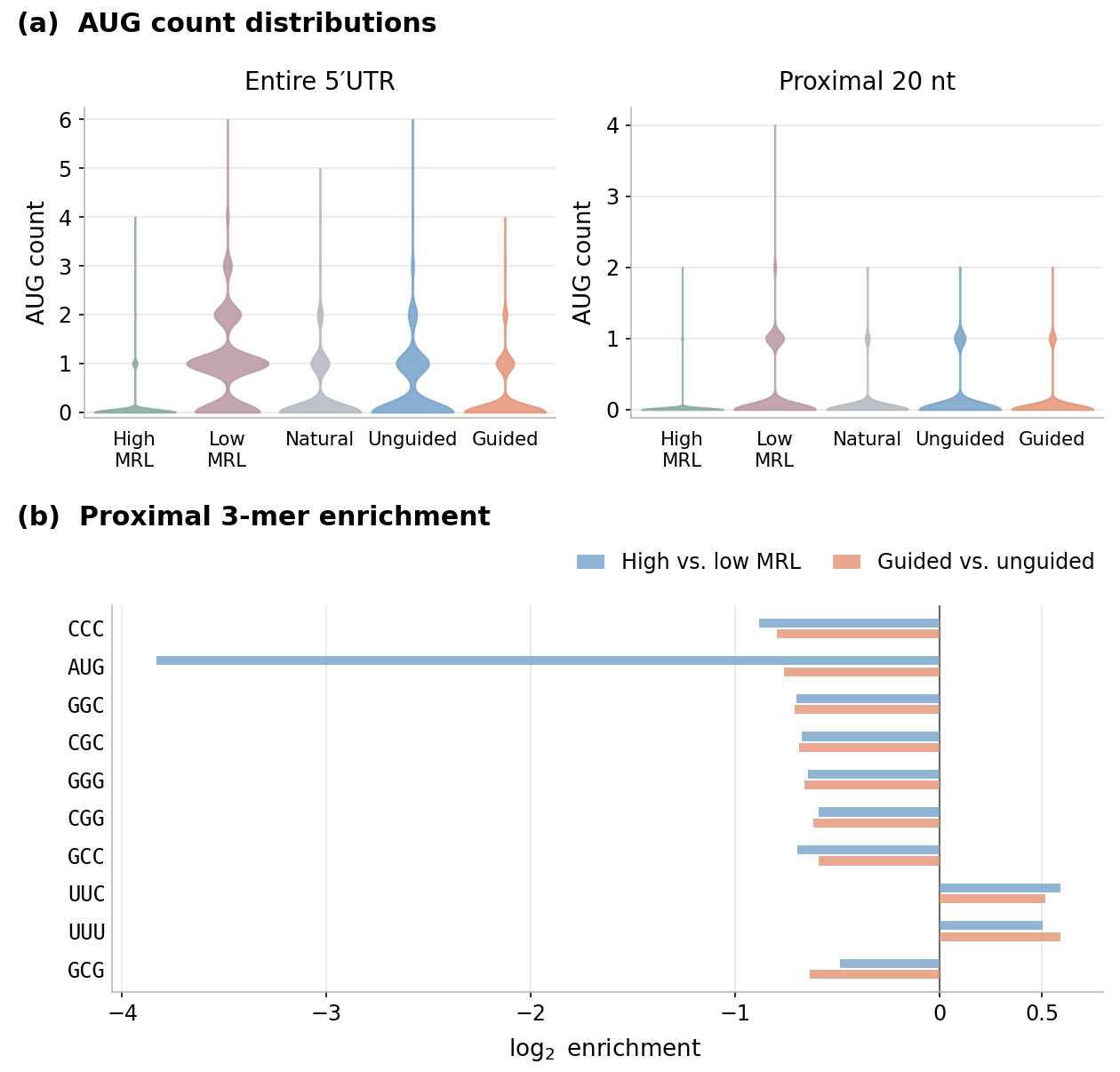}

    \caption{Guidance shifts start-proximal sequence patterns toward
    natural high-MRL trends. \textbf{(a)} Guided samples reduce total
    and proximal \texttt{AUG} counts relative to unguided samples, shifting
    toward the high-MRL anchor distribution. \textbf{(b)}
    Guided-versus-unguided changes in proximal 3-mers broadly follow the
    natural high-versus-low MRL contrast, with \texttt{AUG} depletion
    as the dominant effect.}
    \Description{The upper panel contains violin plots of AUG counts
    across the entire UTR and within the proximal 20 nucleotides.
    Five groups are compared: high-MRL and low-MRL anchors, natural
    references, and unguided and guided UTRMAR samples. High-MRL
    anchors are concentrated near zero AUGs, while low-MRL anchors
    have more upstream AUGs. The lower panel uses paired horizontal
    bars to compare selected proximal 3-mer log2 enrichments.
    Both contrasts deplete AUG and several GC-rich motifs while
    enriching UUC and UUU. The natural high-versus-low contrast
    shows a particularly large AUG depletion.}
    \label{fig:proximal_guidance_shift}
\end{figure}

Beyond benchmark performance, we ask whether UTRMAR guidance changes sequences
in directions that are biologically meaningful rather than merely increasing the
scalar reward. Related work also studies motif-level explanations of drug
synergy predictions~\cite{Chuang2026VINCENT}.
We focus on start-codon-proximal sequence patterns because this
region strongly affects translation initiation, and upstream \texttt{AUG}s can
introduce alternative initiation events or upstream open reading frames that
reduce translation from the main coding sequence~\cite{Calvo2009uORF}. To test
whether guidance follows this known high-MRL direction, Figure~\ref{fig:proximal_guidance_shift}
compares two contrasts: natural high- versus low-MRL 5$'$UTRs, and guided versus
unguided UTRMAR samples.

UTRMAR guidance moves generated sequences toward the natural high-MRL direction.
The clearest shift is a reduction in \texttt{AUG} counts, including both total
\texttt{AUG}s across the generated 5$'$UTR and \texttt{AUG}s in the region
immediately upstream of the start codon. The proximal 3-mer analysis shows the
same directional pattern: guided-versus-unguided motif changes are broadly
aligned with the natural high-versus-low MRL contrast. The strongest signal is
\texttt{AUG}, where the natural contrast is larger but guidance moves in the
same depletion direction.

\noindent\textbf{Observation 2. UTRMAR guidance increases predicted reward while inducing
start-proximal motif shifts that broadly align with natural high-versus-low MRL
contrasts, with upstream \texttt{AUG} depletion as the strongest shared signal.}

\subsubsection{Guidance under biological constraints.}
We test whether UTRMAR can support constrained 5$'$UTR design, where part
of the sequence is fixed by prior biological knowledge and the model must
optimize the remaining positions. This setting is important because practical
RNA design often starts from known regulatory motifs rather than an entirely
unconstrained sequence. We test two hard constraints with distinct biological
roles: a cap-proximal 5$'$TOP-like pyrimidine-rich prefix \texttt{CUUUUC},
motivated by terminal oligopyrimidine mRNAs regulated through mTORC1/LARP1
\cite{Thoreen2012mTORC1,Lahr2017LARP1TOP}, and an \texttt{A}-rich Kozak-compatible
suffix \texttt{AAAACC}, which preserves the key \(-3\) \texttt{A} under an assumed
downstream \texttt{AUGG} start context
\cite{Kozak1986PointMutations,Kozak1987SixNucleotides}. For each motif, we
compare unconstrained unguided, motif-constrained unguided, and
motif-constrained guided generation.

\begin{figure}[t]
    \centering
    \includegraphics[width=\linewidth]{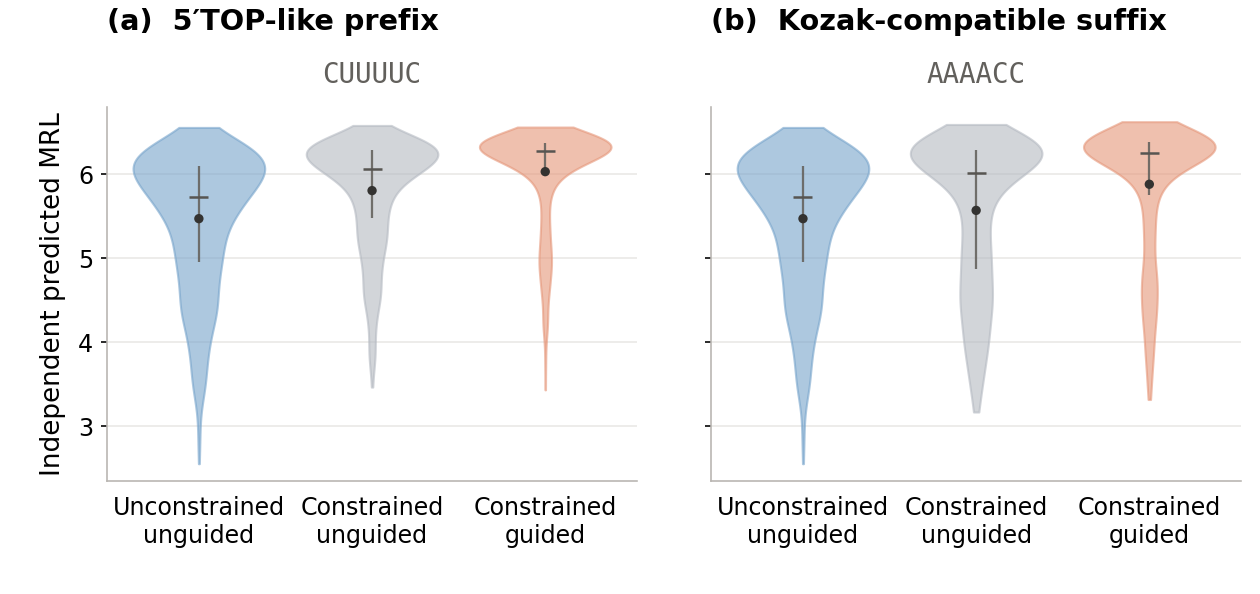}
    \caption{Biologically constrained guided generation. We compare
    unconstrained unguided generation, motif-constrained unguided generation,
    and motif-constrained guided generation for two hard sequence constraints:
    (a) a 5$'$TOP-like prefix \texttt{CUUUUC}; and (b) an A-rich
    Kozak-compatible suffix \texttt{AAAACC}. MRL is scored by an independent
    evaluator. In both settings, motif constraints increase predicted MRL
    relative to unconstrained unguided generation, and guidance further
    improves MRL while preserving 100\% constraint satisfaction.}
    \Description{Two panels compare predicted MRL distributions under
    a CUUUUC prefix constraint and an AAAACC suffix constraint.
    Each panel contains three violin plots for unconstrained unguided,
    constrained unguided, and constrained guided generation.
    In both panels, the constrained guided group has the highest mean
    predicted MRL, followed by constrained unguided generation.
    The distributions overlap, with lower-score tails extending below
    their main concentrations.}
    \label{fig:constraint_guidance}
\end{figure}

Figure~\ref{fig:constraint_guidance} shows that UTRMAR maintains hard motif constraints while still improving predicted MRL. For the 5$'$TOP-like prefix, imposing the motif raises mean predicted MRL from 5.471 to 5.805, and adding guidance further increases it to 6.030. The A-rich
Kozak-compatible suffix shows the same trend, improving from 5.471 to 5.570 and
then to 5.880. All constrained samples exactly preserve the specified motif,
showing that UTRMAR can continue reward-guided optimization around fixed local
design requirements.

\noindent\textbf{Observation 3. UTRMAR supports motif-constrained design: fixed
biological sequence constraints can be enforced exactly while reward guidance
continues to improve the remaining editable positions.}

\subsection{Ablation}

\subsubsection{Efficiency of Soft Future Estimates}

We ablate the soft future estimate because it is the main mechanism that makes
UTRMAR guidance efficient under partial generation. Sequence-level predictors
require a complete input, so a natural alternative is to explicitly complete all
unresolved tokens before each reward query. We implement this baseline as
\emph{Completion-TFG}: at every local denoising step, it rolls out the
unresolved future tokens with the unguided generator, scores the completed
sequence, and backpropagates the reward to the current token. To keep the
baseline computationally feasible, each future-token completion uses one
denoising step.

Completion-TFG is much slower but does not improve optimization quality.
Table~\ref{tab:sequential_tfg_ablation} shows that it achieves similar MRL,
4-mer correlation, diversity, and MFE to default UTRMAR guidance,
despite performing explicit sequential rollouts before reward evaluation. The
runtime, however, is substantially higher. Thus, explicitly completing the future
does not yield a better guidance signal in this setting, while the soft future
estimate avoids the nested rollout cost.

\noindent\textbf{Observation 4. Soft future estimates match explicit completion in
optimization quality while avoiding nested rollout costs.}

\begin{table}[t]
  \caption{Comparison with Completion-TFG on Human25--100 MRL
  optimization. Completion-TFG completes the remaining masked positions before
  each reward evaluation. Runtime is measured for generating 1,000 sequences.}
  \label{tab:sequential_tfg_ablation}
  \centering
  \scriptsize
  \setlength{\tabcolsep}{3pt}
  \resizebox{\columnwidth}{!}{%
  \begin{tabular}{lccccc}
    \toprule
    \textbf{Method}
    & \textbf{Runtime}
    & \textbf{Mean}$\uparrow$
    & \textbf{4-mer}$\uparrow$
    & \textbf{Diversity}$\uparrow$
    & \textbf{MFE}$\downarrow$ \\
    \midrule
    UTRMAR
    & \textbf{0.45 h}
    & \textbf{5.959} & 0.734 & \textbf{0.637} & -14.345 \\
    Completion-TFG
    & 29.2 h
    & 5.950 & \textbf{0.735} & 0.583 & \textbf{-14.539} \\
    \bottomrule
  \end{tabular}%
  }
\end{table}

\subsubsection{Effect of Local Continuous Denoising}

We compare UTRMAR with a separately trained categorical variant
that replaces the local denoising head with direct four-way
nucleotide prediction while retaining masked autoregressive
generation. Table~\ref{tab:categorical_ablation} reports predicted
reward, 4-mer correlation, and diversity under the reported
configurations.

\begin{table}[!t]
    \caption{
        Exploratory comparison with a separately trained categorical
        baseline. Each setting uses 1,000 generated sequences from
        a single run. Reward is scored by the MRL evaluator or
        MTtrans3R for the respective task.
        Higher is better for all metrics.
        Best values within each dataset--task pair are bold;
        ties at the displayed precision share highlighting.
    }
    \label{tab:categorical_ablation}
    \centering
    \small
    \setlength{\tabcolsep}{3.5pt}
    \begin{tabular}{@{}llccc@{}}
        \toprule
        \textbf{Task}
        & \textbf{Method}
        & \textbf{Reward}$\uparrow$
        & \textbf{4-mer}$\uparrow$
        & \textbf{Diversity}$\uparrow$ \\
        \midrule

        \multicolumn{5}{l}{\textbf{Human25--100}} \\
        \midrule
        MRL & Categorical
        & 5.943 & 0.671 & 0.630 \\
        & UTRMAR
        & \textbf{5.959} & \textbf{0.734} & \textbf{0.637} \\

        \addlinespace[2pt]
        TE & Categorical
        & 0.752 & \textbf{0.935} & 0.618 \\
        & UTRMAR
        & \textbf{1.120} & 0.850 & \textbf{0.634} \\

        \midrule
        \multicolumn{5}{l}{\textbf{FiveSpecies}} \\
        \midrule
        MRL & Categorical
        & 5.923 & 0.747 & 0.629 \\
        & UTRMAR
        & \textbf{5.974} & \textbf{0.785} & \textbf{0.636} \\

        \addlinespace[2pt]
        TE & Categorical
        & 0.668 & \textbf{0.949} & 0.613 \\
        & UTRMAR
        & \textbf{1.117} & \textbf{0.949} & \textbf{0.630} \\

        \bottomrule
    \end{tabular}
\end{table}

The reported UTRMAR configurations achieve higher predicted rewards
and diversity in all four settings. The categorical variant has
higher 4-mer correlation on Human25--100 TE and comparable
correlation on FiveSpecies TE, indicating a trade-off between
reward and compositional fidelity. 

\begin{figure}[t]
    \centering
    \includegraphics[width=\linewidth]{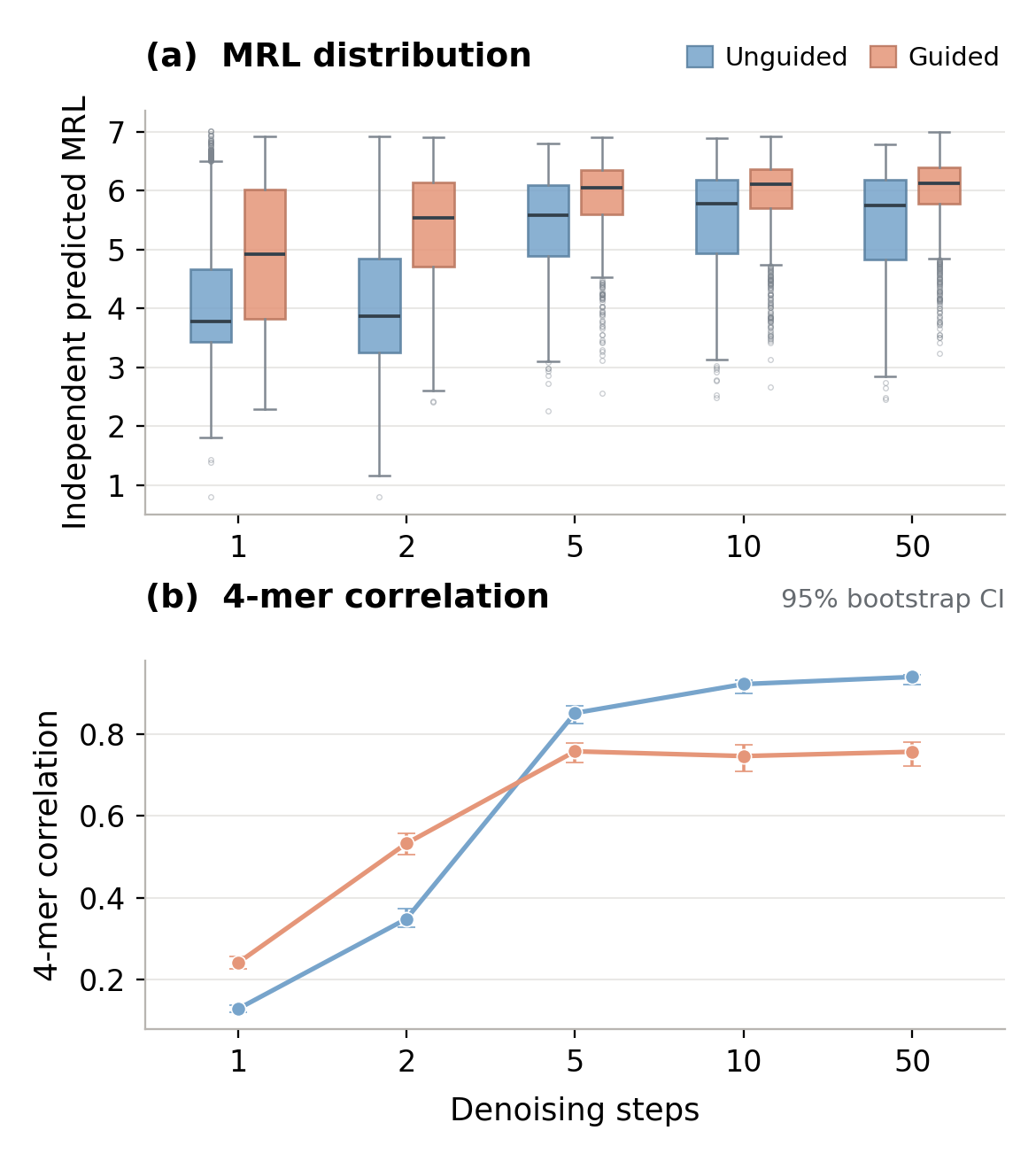}
    \caption{
        Ablation on the number of local denoising steps.
        We compare unguided and guided UTRMAR generation with
        1, 2, 5, 10, and 50 denoising steps.
        (a) Per-sequence MRL distributions scored by the independent
        evaluator.
        (b) Set-level 4-mer correlation to natural references;
        points denote the correlation computed from all generated
        sequences, and error bars show 95\% bootstrap intervals
        obtained by resampling generated sequences with replacement.
    }
    \Description{Two stacked panels compare unguided and guided
    generation at 1, 2, 5, 10, and 50 denoising steps. The upper panel
    shows paired box plots of predicted MRL, with higher medians
    for guided generation at every tested step count. Both groups
    improve substantially by five steps and change less thereafter.
    The lower panel shows 4-mer correlation curves with bootstrap
    confidence intervals. Guided generation has higher correlation
    at one and two steps, whereas unguided generation has higher
    correlation from five steps onward.}
    \label{fig:denoising_step_ablation}
\end{figure}

Figure~\ref{fig:denoising_step_ablation} tests whether local multi-step
denoising is necessary for UTRMAR generation. With only one step,
guided samples have much lower MRL than with five steps
(4.89 vs.\ 5.88), and 4-mer correlation also improves sharply
(0.24 vs.\ 0.76). The gains then saturate: increasing from
10 to 50 steps changes guided MRL only slightly (5.90 vs.\ 5.96)
and leaves 4-mer correlation nearly unchanged (0.75 vs.\ 0.76).
Unguided generation shows the same pattern, improving from
1 to 10 steps (4.27 vs.\ 5.49) but changing little at 50 steps.

\noindent\textbf{Observation 5. Under the reported configurations,
UTRMAR achieves higher predicted rewards and diversity than the
categorical variant. Within UTRMAR, most gains from additional
denoising steps are obtained within 5--10 steps.}

\subsubsection{Sensitivity Analysis of Guidance Parameters}

We analyze how guidance parameters control the reward--naturalness
trade-off and how different parameter combinations affect optimization
outcomes. The default configuration uses guidance scale $20$,
start fraction $0.3$, and guidance temperature $1.0$.
Each evaluated setting comprises $1{,}000$ generated sequences.

\begin{figure}[t]
    \centering
    \includegraphics[width=\columnwidth]{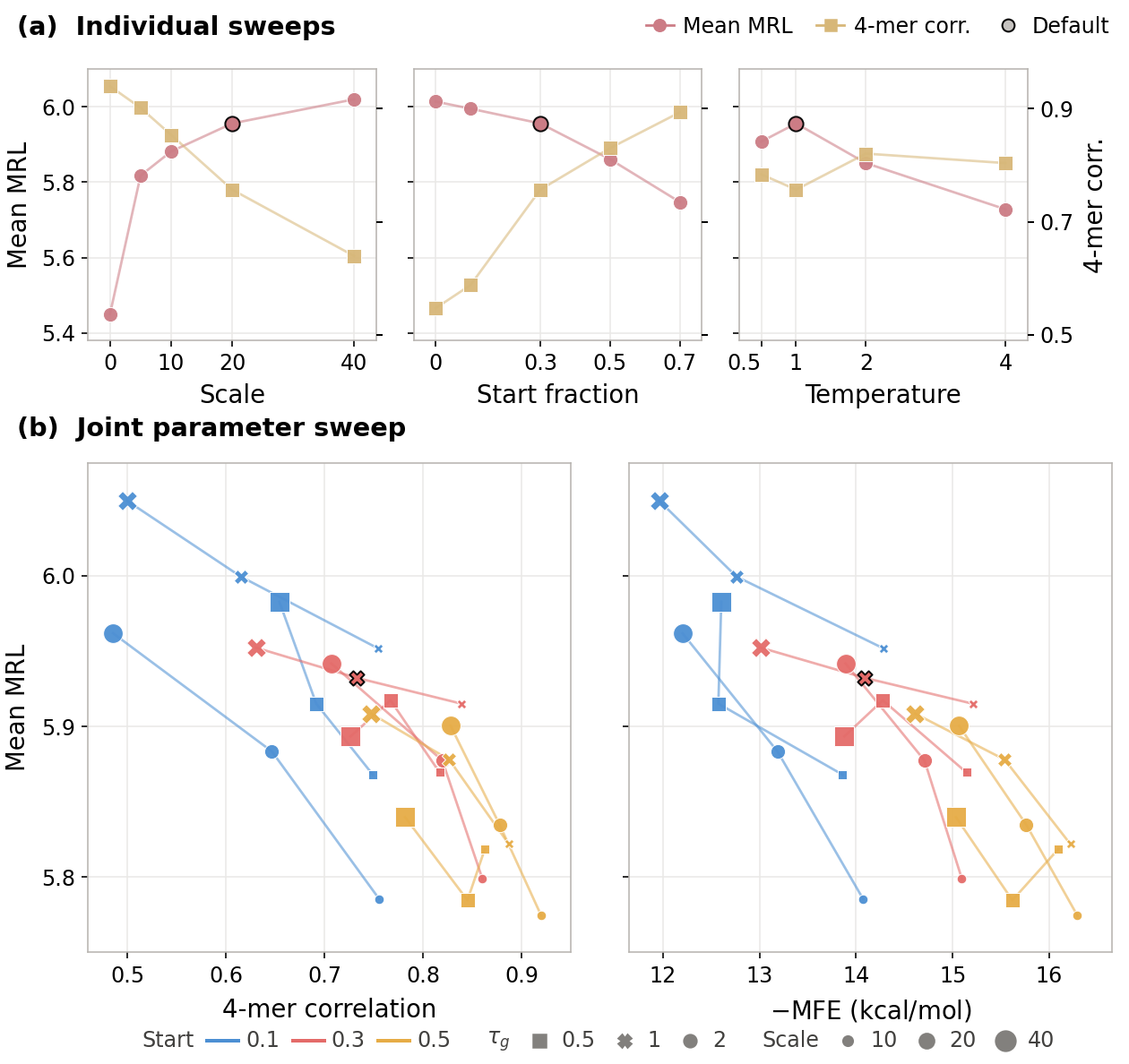}
    \caption{Sensitivity analysis of UTRMAR guidance parameters on
    Human25--100 MRL optimization, with $1{,}000$ sequences per setting.
    (a) Reward--naturalness trade-offs, shown by mean predicted MRL
    and 4-mer correlation as each guidance parameter varies while
    the others remain at their default values.
    (b) Effects of $27$ parameter combinations on mean predicted MRL,
    4-mer correlation (left), and negative MFE (right).
    Lines connect increasing guidance scales
    ($10\rightarrow20\rightarrow40$) at fixed start fraction (color)
    and temperature (marker shape); marker size indicates scale.
    Black-edged markers indicate the default configuration:
    scale $20$, start fraction $0.3$, and temperature $1.0$.
    MRL is scored by the separate evaluation model.}
    \Description{The upper row contains three plots showing mean
    predicted MRL and 4-mer correlation as guidance scale, start
    fraction, and temperature vary. Increasing scale raises MRL
    while reducing 4-mer correlation; delaying guidance produces
    the opposite trend. The lower row contains connected scatter
    plots of MRL against 4-mer correlation and negative MFE for
    27 parameter combinations. Colors distinguish start fractions,
    marker shapes distinguish temperatures, and marker sizes
    distinguish scales. Black outlines identify the default setting.
    The trajectories show how parameter combinations change the
    balance between predicted function and sequence properties.}
    \label{fig:guidance_sensitivity}
\end{figure}

Figure~\ref{fig:guidance_sensitivity}(a) illustrates the
reward--naturalness trade-off, using predicted MRL as the reward and
4-mer correlation as a proxy for natural sequence composition.
Increasing guidance scale from $0$ to $40$ raises mean MRL
(5.450 vs.\ 6.020) but reduces 4-mer correlation (0.940 vs.\ 0.639).
Starting guidance immediately, rather than at 70\% completion, yields
higher MRL (6.014 vs.\ 5.747) but lower 4-mer correlation
(0.547 vs.\ 0.894). The default start fraction $0.3$ balances these
metrics (MRL 5.956, 4-mer correlation 0.757).
Temperature $1.0$ gives the highest MRL among the tested values
(5.956 vs.\ 5.908 at $0.5$ and 5.728 at $4.0$).

Figure~\ref{fig:guidance_sensitivity}(b) shows the effects of different
parameter combinations. We evaluate all $27$ combinations of scales
$\{10,20,40\}$, start fractions $\{0.1,0.3,0.5\}$, and temperatures
$\{0.5,1.0,2.0\}$. Stronger guidance generally increases MRL while
reducing 4-mer correlation and making MFE less negative, but its effect
depends on the parameter combination. At start fraction $0.3$,
increasing scale from $20$ to $40$ raises MRL from 5.932 to 5.952
at temperature $1.0$, but lowers it from 5.917 to 5.893
at temperature $0.5$.
No exact duplicate sequences occur within any evaluated sample set.

\noindent\textbf{Observation 6. Guidance controls the reward--naturalness
trade-off, while its effect on predicted MRL and folding stability
depends on the parameter combination.}

\begin{table*}[!t]
    \caption{
    Comparison of methods on MRL and TE optimization under
    the Human25--100 and FiveSpecies settings.
    Each entry is computed from 1,000 generated sequences in a single run.
    Higher is better for Mean, 4-mer correlation, diversity, and novelty;
    lower is better for MFE.
    Best and second-best values are marked in bold and underlined,
    respectively, within each dataset and optimization task.
    Ties at the displayed precision share highlighting.
  }
  \label{tab:optimization_benchmark}
  \centering
  \small
  \setlength{\tabcolsep}{3.5pt}
  \begin{tabular}{lccccc|ccccc}
    \toprule
    \textbf{Method}
    & \multicolumn{5}{c|}{\textbf{MRL Optimization}}
    & \multicolumn{5}{c}{\textbf{TE Optimization}} \\
    \cmidrule(lr){2-6}
    \cmidrule(lr){7-11}
    & \textbf{Mean}$\uparrow$
    & \textbf{4-mer Corr}$\uparrow$
    & \textbf{Diversity}$\uparrow$
    & \textbf{Novelty}$\uparrow$
    & \textbf{MFE}$\downarrow$
    & \textbf{Mean}$\uparrow$
    & \textbf{4-mer Corr}$\uparrow$
    & \textbf{Diversity}$\uparrow$
    & \textbf{Novelty}$\uparrow$
    & \textbf{MFE}$\downarrow$ \\
    \midrule

    \multicolumn{11}{l}{\textbf{Human25--100}} \\
    \midrule
    CG
    & 5.654 & 0.550 & 0.635 & 0.564 & -11.398
    & -0.031 & 0.609 & \underline{0.635} & 0.563 & -12.008 \\

    SMC
    & 5.955 & 0.733 & 0.006 & 0.562 & -13.917
    & -0.048 & 0.721 & 0.005 & 0.556 & -14.259 \\

    TDS
    & 5.868 & 0.589 & 0.004 & 0.552 & -10.691
    & -0.183 & 0.727 & 0.004 & 0.552 & \underline{-15.382} \\

    UTRGAN
    & 5.779 & 0.558 & 0.584 & \underline{0.574} & -12.655
    & 1.039 & 0.549 & 0.597 & \underline{0.568} & -13.439 \\

    Fast SeqProp
    & 5.617 & -0.085 & 0.636 & \textbf{0.590} & -12.305
    & 0.883 & -0.154 & 0.621 & \textbf{0.590} & -12.829 \\

    MOBO-5UTR
    & \textbf{5.977} & \textbf{0.736} & \textbf{0.640}
    & 0.189 & \underline{-14.069}
    & \underline{1.042} & \textbf{0.895} & \textbf{0.639}
    & 0.219 & -14.507 \\

    \addlinespace[1pt]
    UTRMAR
    & \underline{5.959} & \underline{0.734} & \underline{0.637}
    & 0.567 & \textbf{-14.345}
    & \textbf{1.120} & \underline{0.850} & 0.634
    & 0.561 & \textbf{-15.427} \\

    \midrule
    \multicolumn{11}{l}{\textbf{FiveSpecies}} \\
    \midrule
    CG
    & 5.782 & 0.438 & \textbf{0.642} & \underline{0.553} & -12.715
    & 0.063 & 0.511 & \textbf{0.640} & \underline{0.547} & -12.810 \\

    SMC
    & 5.789 & 0.703 & 0.005 & 0.537 & -13.882
    & -0.186 & 0.868 & 0.005 & 0.532 & \underline{-16.688} \\

    TDS
    & 5.355 & 0.760 & 0.005 & 0.501 & -14.494
    & -0.168 & 0.814 & 0.004 & 0.522 & -14.691 \\

    UTRGAN
    & 5.762 & 0.510 & 0.574 & 0.531 & -9.306
    & \underline{1.052} & 0.558 & 0.586 & 0.523 & -8.389 \\

    Fast SeqProp
    & 5.662 & -0.130 & \underline{0.637} & \textbf{0.570} & -12.892
    & 0.894 & -0.143 & 0.626 & \textbf{0.569} & -13.692 \\

    MOBO-5UTR
    & \underline{5.965} & \underline{0.774} & \textbf{0.642}
    & 0.176 & \textbf{-15.285}
    & 1.029 & \underline{0.892} & \textbf{0.640}
    & 0.207 & -16.172 \\

    \addlinespace[1pt]
    UTRMAR
    & \textbf{5.974} & \textbf{0.785} & 0.636
    & 0.545 & \underline{-15.134}
    & \textbf{1.117} & \textbf{0.949} & \underline{0.630}
    & 0.538 & \textbf{-16.901} \\

    \bottomrule
  \end{tabular}
\end{table*}

\subsubsection{Label-Supervised Prefix Guidance}

We test whether UTRMAR can further benefit from supervised labels when they are
available. We evaluate \emph{UTRMAR-Supervised}, a future-discriminator-style
variant~\cite{Yang2021FUDGE} that generates left to right and uses a supervised
prefix classifier to reweight the four candidate nucleotides before fixing each
token.

Table~\ref{tab:utrmar_supervised_ablation} shows that supervised prefix guidance
improves UTRMAR under labeled MRL data. UTRMAR-Supervised increases mean MRL
from 5.959 to 6.036 and 4-mer correlation from 0.734 to 0.941, while preserving
comparable diversity (0.637 vs.\ 0.632). This improvement comes at the cost of
an additional supervised classifier, whereas default UTRMAR remains training-free.

\noindent\textbf{Observation 7. Supervised prefix guidance improves reward and
naturalness, but at the cost of label-dependent control.}

\begin{table}[!t]
  \caption{Effect of label-supervised prefix guidance on Human25--100 MRL
optimization. UTRMAR-Supervised uses an additional prefix classifier to reweight
candidate nucleotides before commitment. Higher is better except for MFE.}
  \label{tab:utrmar_supervised_ablation}
  \centering
  \scriptsize
  \setlength{\tabcolsep}{3pt}
  \resizebox{\columnwidth}{!}{%
  \begin{tabular}{lccccc}
    \toprule
    \textbf{Method}
    & \textbf{Mean}$\uparrow$
    & \textbf{4-mer Corr}$\uparrow$
    & \textbf{Diversity}$\uparrow$
    & \textbf{Novelty}$\uparrow$
    & \textbf{MFE}$\downarrow$ \\
    \midrule
    UTRMAR
    & 5.959 & 0.734 & \textbf{0.637} & \textbf{0.567} & -14.345 \\
    UTRMAR-Supervised
    & \textbf{6.036} & \textbf{0.941} & 0.632 & 0.560 & \textbf{-16.539} \\
    \bottomrule
  \end{tabular}%
  }
\end{table}

\subsubsection{Ablation on Masking Strategy}

We compare default uniform random masking with a base-balanced masking
variant under the same task-specific guidance and evaluation settings.
Table~\ref{tab:masking_ablation} shows that base balancing yields similar
or lower predicted MRL but substantially reduces 4-mer correlation on
both datasets. Although it increases predicted TE, this gain also comes
with a large reduction in 4-mer correlation. These results support
uniform random masking as the default for balancing predicted function
and compositional fidelity.

\begin{table}[t]
    \caption{Comparison of masking strategies. Each setting uses
    1,000 generated sequences from a single run. Mean denotes the
    task-specific predicted score; 4-mer denotes 4-mer Pearson
    correlation. Higher values are better for both metrics,
    with the larger value in each comparison shown in bold.}
    \label{tab:masking_ablation}
    \centering
    \small
    \setlength{\tabcolsep}{3pt}
    \begin{tabular}{lcccc}
        \toprule
        & \multicolumn{2}{c}{Random masking}
        & \multicolumn{2}{c}{Base-balanced} \\
        \cmidrule(lr){2-3}
        \cmidrule(lr){4-5}
        \textbf{Dataset / Task}
        & Mean$\uparrow$ & 4-mer$\uparrow$
        & Mean$\uparrow$ & 4-mer$\uparrow$ \\
        \midrule
        Human25--100 / MRL
        & 5.959 & \textbf{0.734}
        & \textbf{5.960} & 0.191 \\
        FiveSpecies / MRL
        & \textbf{5.974} & \textbf{0.785}
        & 5.934 & 0.205 \\
        Human25--100 / TE
        & 1.120 & \textbf{0.850}
        & \textbf{1.274} & 0.195 \\
        FiveSpecies / TE
        & 1.117 & \textbf{0.949}
        & \textbf{1.275} & 0.327 \\
        \bottomrule
    \end{tabular}
\end{table}

\noindent\textbf{Observation 8. Uniform random masking better preserves
4-mer composition; base balancing improves predicted TE but provides
no consistent MRL benefit.}

\section{Limitations and Ethical Considerations}

UTRMAR is evaluated using computational predictors rather than direct
measurements of translation. Although we use independent predictors where
possible and report multiple sequence-quality metrics, predicted MRL and TE
remain imperfect proxies for cellular function and may miss effects of cell
type, transcript context, RNA modifications, and delivery conditions.
Top-ranked sequences therefore require validation through reporter assays
or targeted experiments.

Training-free guidance depends on the frozen predictor's accuracy and domain
coverage; poor calibration outside its training distribution may favor
high-scoring sequences that fail experimentally. Supervised guidance
additionally requires reliable labels, which are often scarce. Uncertainty
estimation and cross-domain calibration could improve reliability.
Related molecular-learning work studies out-of-distribution
detection~\cite{Shen2024PGRMOOD} and sharpness-aware training for
generalization~\cite{Wang2024GraphSAM}.

UTRMAR targets noncoding regulatory RNA and is not intended for protein-coding
or pathogen design. Practical deployment in therapeutic and synthetic-biology
workflows requires experimental validation, task-specific safety review,
and screening of downstream applications.

\section{Generative AI Usage}

Generative AI tools assisted with writing, editing, code development,
and figure captions and descriptions. The authors reviewed and verified
all scientific claims, experimental designs, code, figures, and final text.
These tools were not used to fabricate or alter experimental data,
replace domain-expert interpretation, or make autonomous scientific
decisions.

\section{Conclusion}

We introduced UTRMAR for controllable 5$'$UTR design, combining bidirectional
masked autoregressive modeling with local continuous denoising. Soft estimates
of unresolved nucleotides enable efficient training-free guidance during
partial generation, before each selected nucleotide is committed.
Experiments show competitive predicted MRL and TE, maintained diversity,
and favorable sequence-quality trade-offs. Biological analyses reveal
interpretable sequence shifts, while constrained generation preserves
specified motifs exactly. These results support local denoising as an
interface between discrete RNA generation and differentiable predictor-guided
optimization.

\begin{acks}
We thank the anonymous reviewers for their constructive feedback,
which helped improve this paper. This work was supported in part
by the National Science Foundation (NSF) under Grants CNS-2431516
and IIS-2551751, and by the National Institutes of Health (NIH)
under Grant 1OT2OD038051-01.
\end{acks}

\bibliographystyle{ACM-Reference-Format}
\bibliography{reference}

\appendix

\section{Derivation of Guidance Complexity}
\label{app:guidance_cost}

We compare token-wise denoising-head evaluation counts under a fixed
reveal order, counting one evaluation per token even when multiple
tokens are processed in a batch. This accounting excludes context
encoding, reward-model forward and backward passes, and
position-selection overhead. Unguided UTRMAR fixes one token at each
generation step and applies \(N\) local denoising steps, giving
\(O(LN)\) denoising-head work for a length-\(L\) sequence.

For explicit-completion training-free guidance, each reward query
requires a complete clean-sequence estimate. At generation step \(i\),
completing the \(L-i\) unresolved future tokens costs
\(O((L-i)N_{\mathrm{roll}})\), where \(N_{\mathrm{roll}}\) is the number
of denoising steps used per future token. Because this completion is
repeated inside all \(N\) denoising steps of the selected token, the
additional work is
\begin{equation}
\sum_{i=1}^{L}
O\!\left(N(L-i)N_{\mathrm{roll}}\right)
=
O(L^2NN_{\mathrm{roll}}).
\end{equation}
The total denoising-head work for explicit-completion guidance is
therefore
\begin{equation}
O(LN+L^2NN_{\mathrm{roll}}).
\end{equation}

UTRMAR instead constructs one-step soft estimates for unresolved
tokens once per generation step and reuses them throughout the
selected token's local denoising trajectory. The additional work is
\begin{equation}
\sum_{i=1}^{L}O(L-i)=O(L^2),
\end{equation}
giving a total denoising-head evaluation cost of
\begin{equation}
O(LN+L^2).
\end{equation}

These expressions isolate the work associated with local denoising
and future-sequence estimation under a fixed reveal order. The
implemented confidence-based sampling policy also incurs
position-selection probes, including during explicit-completion
rollouts, which are outside this simplified accounting. The reported
wall-clock runtimes measure the implemented sampling procedures,
including these additional operations.

\section{Guided Inference Algorithm}
\label{app:guided_algorithm}

Algorithm~\ref{alg:utrmar_guided} summarizes the local reward-guided denoising
procedure used at one generation step. The full sampler starts from a fully
masked sequence, repeatedly selects one unresolved token, applies this local
procedure, fixes the selected token, and continues until all positions are
generated.

\begin{algorithm}[t]
\caption{Local Reward-Guided Denoising at Generation Step \(i\)}
\label{alg:utrmar_guided}
\begin{algorithmic}[1]
\Require Partial sequence \(x_{<i}\), denoising grid
\(1=\tau_0>\tau_1>\cdots>\tau_N=0\), frozen predictor \(R\),
guidance scale \(\gamma\), softmax temperature \(T_{\mathrm{soft}}\)
\Ensure Fixed token \(x_i\)
\State Encode \(x_{<i}\) and obtain the selected-token context vector \(\mathbf{h}_i\)
\State Initialize local latent \(\mathbf{z}_i^{(0)}\sim\mathcal{N}(\mathbf{0},I_d)\)
\State Compute one-step soft estimates \(\{\mathbf{q}_k:k>i\}\) for unresolved tokens
\For{\(j=0,\ldots,N-1\)}
    \State \(\boldsymbol{\ell}_i^{(j)}
    \gets D_\theta(\mathbf{z}_i^{(j)},\mathbf{h}_i,\tau_j)\)
    \State \(\boldsymbol{\pi}_i^{(j)}
    \gets \mathrm{softmax}(\boldsymbol{\ell}_i^{(j)}/T_{\mathrm{soft}})\)
    \State Construct \(\mathbf{E}_R^{(i,j)}\) using Eq.~\eqref{eq:soft_complete_input}
    \State \(\bar{\boldsymbol{\ell}}_i^{(j)}
    \gets
    \boldsymbol{\ell}_i^{(j)}
    +
    \gamma\nabla_{\boldsymbol{\ell}_i^{(j)}}R(\mathbf{E}_R^{(i,j)})\)
    \State \(\bar{\boldsymbol{\pi}}_i^{(j)}
    \gets \mathrm{softmax}(\bar{\boldsymbol{\ell}}_i^{(j)}/T_{\mathrm{soft}})\)
    \State \(\hat{\mathbf{z}}_{0,i}^{(j)}
    \gets
    \sum_{c\in\mathcal{V}}
    [\bar{\boldsymbol{\pi}}_i^{(j)}]_c\,\mathbf{e}(c)\)
    \State \(\eta_j\gets(\tau_j-\tau_{j+1})/\tau_j\)
    \State \(\mathbf{z}_i^{(j+1)}
    \gets
    \mathbf{z}_i^{(j)}
    +
    \eta_j(\hat{\mathbf{z}}_{0,i}^{(j)}-\mathbf{z}_i^{(j)})\)
\EndFor
\State Sample or greedily select \(x_i\) from \(\bar{\boldsymbol{\pi}}_i^{(N-1)}\)
\State \Return \(x_i\)
\end{algorithmic}
\end{algorithm}

\begin{table*}[!t]
    \caption{Cross-predictor evaluation using UTR-LM on MRL and TE
    optimization. Each entry reports the mean $\pm$ standard deviation
    across three independent generation seeds, with 1,000 sequences
    per seed. UTR-LM score denotes the task-specific predicted MRL
    or TE score. Higher values are better for all reported metrics.
    Best and second-best mean values are shown in bold and underlined,
    respectively, within each dataset and task among the five
    compared methods.}
    \label{tab:utrlm_cross_evaluation}
    \centering
    \small
    \setlength{\tabcolsep}{5pt}
    \begin{tabular}{llcccc}
        \toprule
        \textbf{Dataset}
        & \textbf{Method}
        & \textbf{UTR-LM score}$\uparrow$
        & \textbf{4-mer Corr}$\uparrow$
        & \textbf{Diversity}$\uparrow$
        & \textbf{Novelty}$\uparrow$ \\
        \midrule

        \multicolumn{6}{l}{\textbf{MRL Optimization}} \\
        \midrule

        Human25--100
        & CG
        & $6.776 \pm 0.028$
        & $0.532 \pm 0.020$
        & $\mathbf{0.637 \pm 0.003}$
        & $\underline{0.566 \pm 0.002}$ \\

        & SMC
        & $\mathbf{6.965 \pm 0.153}$
        & $0.702 \pm 0.174$
        & $0.005 \pm 0.001$
        & $0.564 \pm 0.005$ \\

        & TDS
        & $6.807 \pm 0.206$
        & $\mathbf{0.743 \pm 0.045}$
        & $0.005 \pm 0.001$
        & $0.543 \pm 0.014$ \\

        & UTRGAN
        & $6.715 \pm 0.025$
        & $0.739 \pm 0.007$
        & $0.591 \pm 0.002$
        & $\mathbf{0.579 \pm 0.001}$ \\

        & UTRMAR
        & $\underline{6.950 \pm 0.006}$
        & $\underline{0.740 \pm 0.012}$
        & $\underline{0.635 \pm 0.002}$
        & $0.565 \pm 0.002$ \\

        \midrule

        FiveSpecies
        & CG
        & $6.859 \pm 0.025$
        & $0.408 \pm 0.050$
        & $\mathbf{0.642 \pm 0.001}$
        & $\underline{0.555 \pm 0.003}$ \\

        & SMC
        & $\underline{6.863 \pm 0.215}$
        & $0.668 \pm 0.035$
        & $0.005 \pm 0.001$
        & $0.536 \pm 0.004$ \\

        & TDS
        & $6.786 \pm 0.363$
        & $0.745 \pm 0.147$
        & $0.005 \pm 0.001$
        & $0.517 \pm 0.015$ \\

        & UTRGAN
        & $6.774 \pm 0.025$
        & $\underline{0.781 \pm 0.015}$
        & $0.587 \pm 0.002$
        & $\mathbf{0.560 \pm 0.001}$ \\

        & UTRMAR
        & $\mathbf{7.004 \pm 0.052}$
        & $\mathbf{0.796 \pm 0.022}$
        & $\underline{0.634 \pm 0.003}$
        & $0.543 \pm 0.002$ \\

        \midrule
        \multicolumn{6}{l}{\textbf{TE Optimization}} \\
        \midrule

        Human25--100
        & CG
        & $-0.570 \pm 0.015$
        & $0.575 \pm 0.035$
        & $\mathbf{0.635 \pm 0.001}$
        & $\underline{0.564 \pm 0.002}$ \\

        & SMC
        & $-0.564 \pm 0.055$
        & $\underline{0.831 \pm 0.055}$
        & $0.005 \pm 0.001$
        & $0.544 \pm 0.013$ \\

        & TDS
        & $-0.592 \pm 0.058$
        & $0.732 \pm 0.006$
        & $0.005 \pm 0.001$
        & $0.551 \pm 0.006$ \\

        & UTRGAN
        & $\mathbf{-0.519 \pm 0.003}$
        & $0.772 \pm 0.014$
        & $0.600 \pm 0.002$
        & $\mathbf{0.572 \pm 0.001}$ \\

        & UTRMAR
        & $\underline{-0.520 \pm 0.008}$
        & $\mathbf{0.885 \pm 0.006}$
        & $\underline{0.618 \pm 0.001}$
        & $0.554 \pm 0.001$ \\

        \midrule

        FiveSpecies
        & CG
        & $-0.568 \pm 0.011$
        & $0.492 \pm 0.049$
        & $\mathbf{0.641 \pm 0.000}$
        & $\underline{0.548 \pm 0.003}$ \\

        & SMC
        & $\underline{-0.534 \pm 0.054}$
        & $0.714 \pm 0.148$
        & $0.005 \pm 0.002$
        & $0.528 \pm 0.008$ \\

        & TDS
        & $-0.648 \pm 0.007$
        & $0.657 \pm 0.136$
        & $0.005 \pm 0.001$
        & $0.539 \pm 0.016$ \\

        & UTRGAN
        & $-0.545 \pm 0.010$
        & $\underline{0.815 \pm 0.010}$
        & $0.597 \pm 0.003$
        & $\mathbf{0.556 \pm 0.001}$ \\

        & UTRMAR
        & $\mathbf{-0.483 \pm 0.003}$
        & $\mathbf{0.947 \pm 0.009}$
        & $\underline{0.629 \pm 0.002}$
        & $0.537 \pm 0.002$ \\

        \bottomrule
    \end{tabular}
\end{table*}

\section{Cross-Predictor Evaluation with UTR-LM}
\label{app:utrlm_cross_evaluation}

To assess whether the comparative results persist under a different
evaluation predictor, we evaluate UTRMAR alongside CG, SMC, TDS,
and UTRGAN using UTR-LM~\cite{Chu2024UTRLM} for both MRL and TE.
UTR-LM is not used as a guidance model by any of these five methods.
For each method, dataset, and optimization task, we generate
1,000 sequences with each of three independent random seeds.
Table~\ref{tab:utrlm_cross_evaluation} reports the mean and standard
deviation across the three seed-level results, together with
4-mer correlation, diversity, and novelty.

For MRL optimization, UTRMAR achieves the highest mean UTR-LM score
and 4-mer correlation on FiveSpecies among the compared methods.
On Human25--100, its predicted MRL is close to that of SMC
(6.950 vs.\ 6.965), while retaining substantially higher diversity
(0.635 vs.\ 0.005). SMC and TDS exhibit low diversity across both
datasets despite competitive scores in some settings.

For TE optimization, UTRMAR achieves the highest mean UTR-LM score
and 4-mer correlation on FiveSpecies. On Human25--100, its predicted
TE score is numerically close to that of UTRGAN
($-0.520$ vs.\ $-0.519$), with higher 4-mer correlation
(0.885 vs.\ 0.772) and diversity (0.618 vs.\ 0.600).
Overall, these results support competitive performance under an
evaluation predictor that is not used for guidance, with a
favorable balance of predicted function, compositional fidelity,
and diversity.

\section{Start-Codon-Proximal Structural Profiles}
\label{app:startprox_structure}

\begin{figure}[!htbp]
    \centering
    \includegraphics[width=0.95\linewidth]{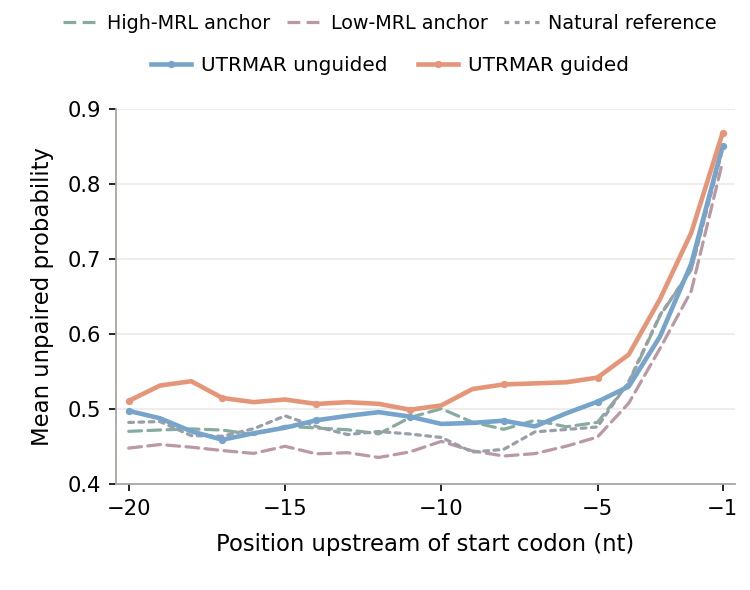}
    \caption{Mean unpaired-probability profiles over the 20 nt immediately
    upstream of the start codon. Guided UTRMAR samples show the highest mean
    accessibility, whereas the low-MRL anchor is consistently the least
    accessible.}
    \Description{Line plot of mean unpaired probability at positions
    -20 to -1 upstream of the start codon. Five curves represent
    high-MRL anchors, low-MRL anchors, natural references, and
    unguided and guided UTRMAR samples. Probabilities remain
    relatively flat through most of the window and rise steeply
    near the start codon. The guided profile generally lies above
    the other groups, while the low-MRL anchor lies lowest.
    Natural references, high-MRL anchors, and unguided samples
    have overlapping profiles over much of the window.}
    \label{fig:appendix_startprox_unpaired}
\end{figure}

Figure~\ref{fig:appendix_startprox_unpaired} compares mean unpaired
probabilities over the 20 nt immediately upstream of the start codon. The
low-MRL anchor is consistently the least accessible, whereas guided UTRMAR
samples show the highest mean accessibility. Increased accessibility near the
3$'$ end of the 5$'$UTR is consistent with reduced structural obstruction to
ribosomal scanning and translation initiation
\cite{Kozak1986SecondaryStructure,Babendure2006mRNAStructure}. The guided
profile exceeds both the natural reference and the high-MRL anchor over much of
the window, suggesting an amplified predicted shift toward a more open
start-proximal structure.

\end{document}